\documentclass[letterpaper, 10 pt, conference]{ieeeconf}  

\IEEEoverridecommandlockouts                              

\usepackage{CJKutf8}
\usepackage{cite}
\usepackage{amsmath,amssymb,amsfonts}
\usepackage{algorithmic}
\usepackage{graphicx}
\usepackage{textcomp}
\usepackage{xcolor}
\usepackage{mathtools}
\usepackage{tabularx}
\usepackage{bm}
\usepackage{algorithm}
\usepackage{algorithmic}
\usepackage{amsmath}
\usepackage{mathtools}
\usepackage{empheq}
\usepackage{bbding}
\usepackage{pifont}
\usepackage{wasysym}
\usepackage{amssymb}
\usepackage{comment}

\usepackage{tabularray}
\usepackage{threeparttable}

\usepackage{mathrsfs}
\usepackage{url}
\usepackage{eso-pic} 

\usepackage{etoolbox}
\newcommand{\IEEEcopyrightnotice}{%
  \AddToShipoutPictureFG*{%
    \AtPageUpperLeft{%
      \put(\LenToUnit{0.75in},\LenToUnit{-0.45in}){%
        \parbox[t]{7.0in}{%
          \normalfont\fontsize{8}{9}\selectfont
          \copyright~2026 IEEE. Personal use of this material is permitted. Permission from IEEE must be obtained for all other uses, in any current or future media, including reprinting/republishing this material for advertising or promotional purposes, creating new collective works, for resale or redistribution to servers or lists, or reuse of any copyrighted component of this work in other works.
        }%
      }%
    }%
  }%
}
\title{\LARGE \bf
State-Dependent Effects of Leg Linkage Mechanisms on Joint-Space Dynamics in Humanoid Robots
}

\author{Kenya Mori$^{1}$, Shoichi Matsuda$^{1}$, Taiki Ishigaki$^{1}$, Mehdi Benallegue$^{2}$, \\Marwan Hamze$^{1}$, Soh Yukizaki$^{3}$ and Eiichi Yoshida$^{1}$
\thanks{*This work was supported by the JSPS Grant-in-Aid for Scientific Research (S) under Grant 22H05002.}
\thanks{$^{1}$ Department of Medical and Robotic Engineering Design, Tokyo University of Science, Tokyo, Japan.}%
\thanks{$^{2}$ CNRS–AIST (JRL) Joint Robotics Laboratory, National Institute of Advanced Industrial Science and Technology (AIST), Ibaraki, Japan.}
\thanks{$^{3}$ Kawasaki Heavy Industries, Ltd.}
\thanks{Corresponding author: {\tt\small kenya.mori@rs.tus.ac.jp}}
}

\begin{document}

\maketitle
\IEEEcopyrightnotice
\thispagestyle{empty}
\pagestyle{empty}

\begin{abstract}
Linkage mechanisms are commonly incorporated into humanoid robots to improve their motion capabilities. Although these mechanisms contribute to reducing distal inertia, they also make torque transmission from the actuators to the joints state-dependent. These state-dependent variations may introduce discrepancies between simulation and hardware, but their influence has not been sufficiently investigated. In this study, we explicitly incorporate linkage mechanisms into the joint-level dynamics of a humanoid robot and investigate how they induce state-dependent variations in quantities such as the reflected motor inertia. Simulation results demonstrate that the influence of the linkage mechanisms depends on the robot's motion and becomes particularly significant during dynamic motions involving a wide range of joint configurations. Experiments using a real humanoid robot further show that explicit linkage modeling can improve the reproduction of hardware responses, particularly during large-amplitude motions. These findings provide a basis for future investigations into the impact of explicit linkage modeling on learning-based control and Sim-to-Real transfer.
\end{abstract}

\section{INTRODUCTION}
The design of humanoid robots must satisfy conflicting requirements: accommodating sensors and actuators within a limited space while maintaining high dynamic motion capability. In particular, the leg structure plays a crucial role in locomotion tasks such as walking, running, jumping, and balance control \cite{Kojima:2019,Batto:2023}.

A common design strategy is to reduce distal leg inertia by placing heavy actuators closer to the torso. Lower distal inertia reduces the effort required to accelerate and decelerate the swing leg and can improve dynamic motion performance \cite{Kim:2022}. For this reason, several recent humanoid robots use linkage mechanisms to transmit actuator motion to joints located farther along the kinematic chain \cite{Ficht:2021,Hoffman:2024}.

For these robots, kinematic and dynamic transformations between the joint space and the actuator space are required. Some humanoid platforms implement these transformations within the low-level controller of the robot hardware, allowing motion generation to be performed entirely in the joint space while actuator control is handled independently \cite{Kakiuchi:2017,Wang:2025}. Consequently, the linkage mechanisms are hidden from users. A similar abstraction is often used in simulation. Linkage mechanisms are omitted and replaced by independent revolute joints, as in simulations of the Unitree G1 \cite{Unitree:G1} and Booster Robotics T1 \cite{Booster:T1}.

\begin{figure}[t]
  \begin{center}
    \includegraphics[width=90mm, trim=0mm 0mm 95mm 0mm, clip]{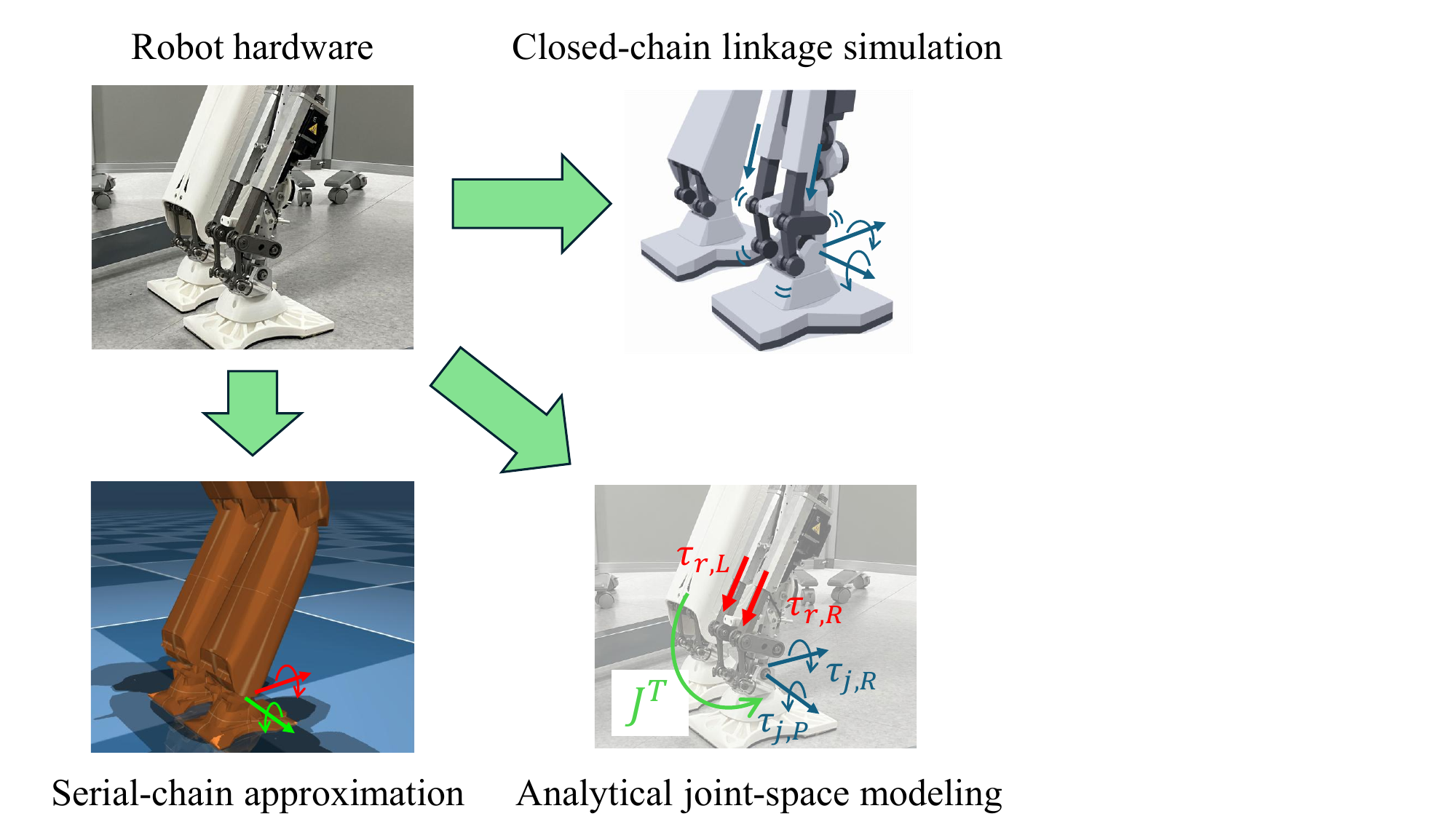}
  \end{center}
  \caption{Approaches to simulating linkage mechanisms. Serial-chain models are simple but neglect linkage effects, whereas parallel-linkage models require substantial modeling effort. Analytical models provide a practical alternative.}
  \label{fig_overview}
\end{figure}

\textcolor{black}{However, previous studies have pointed out that motion optimization and learning based on such simplified models may produce suboptimal motions by ignoring the kinematic characteristics and singularities of linkage mechanisms \cite{Tanaka:2025}. }Furthermore, the effective joint stiffness and damping generated by actuator-level PD controllers differ from those observed at the joint level due to the linkage mechanism \cite{Ruscelli:2018,Lutz:2025}. Although explicit modeling of linkage mechanisms in physics simulators is possible, some robot description formats, such as the standard URDF, do not support closed-loop mechanisms or require additional extensions to represent them \cite{Batto:2025}. Even when supported by the simulator, implementing closed-loop mechanisms requires additional modeling effort and incurs higher computational costs than simplified serial-chain approximations. These modeling approaches and their characteristics are summarized in Fig.~\ref{fig_overview}.

This issue is especially relevant to reinforcement-learning (RL)-based control. Policies are commonly trained in simulation and then deployed on hardware, and their performance depends strongly on the accuracy of the simulated actuator and joint dynamics \cite{Masuda:2023}. Actuator dynamics are known to be a major source of the Sim-to-Real gap in legged robots. \textcolor{black}{Linkage mechanisms modify these dynamics in a configuration-dependent manner, yet their influence on simulation fidelity has received limited attention.}

\textcolor{black}{This study investigates the influence of linkage mechanisms on joint dynamics and hardware-response prediction. }Instead of explicitly simulating the full closed-loop structure, we represent its effect using an analytical model incorporated into the joint-space dynamics. We use this model to investigate the motion conditions under which linkage modeling affects dynamic-response prediction. The resulting model is evaluated through simulation and real-robot experiments.

The main contributions of this study are:
\begin{itemize}
 \item We formulate the effects of linkage mechanisms on torque transmission, reflected inertia, velocity-dependent torque, and friction in a unified joint-space dynamics model.
 \item We apply the proposed formulation to multiple types of lower-body linkage mechanisms in a humanoid robot.
 \item Through simulation and real-robot system identification, we show that the accuracy of simplified models depends on the motion range and speed, and that explicit linkage modeling becomes important for wide and dynamic motions.
\end{itemize}

\section{RELATED WORKS}

\subsection{Modeling Parallel Linkages in Humanoid Robots}

Closed-loop linkage mechanisms can be represented as kinematic constraints in whole-body models. This allows motion optimization to account for the geometry and force transmission of the actual mechanism \cite{Mronga:2022}. Explicitly considering a parallel linkage can also reduce the actuator effort required to execute a motion compared with optimization based on a simplified serial model \cite{Matteis:2025}.

The actuators within these mechanisms are typically driven by PD controllers with constant gains. However, because the mapping between joint motion and actuator motion is nonlinear, constant actuator-side gains result in configuration-dependent stiffness and damping at the joint level \cite{Ruscelli:2018}. A simulator that instead applies constant PD gains directly in joint space therefore does not reproduce the same closed-loop behavior as the physical robot. This discrepancy can contribute to the Sim-to-Real gap.

Several studies have addressed this issue at the policy or controller level.  In \cite{Zhang:2025}, an RL policy was trained  in actuator space so that the policy directly commands the coordinates in which the physical PD controller operates. In contrast, the policy was trained using a serial approximation with constant joint-space PD gains in \cite{Lutz:2025}. During deployment, they used configuration-dependent actuator-side gains designed to reproduce the desired joint-space stiffness and damping.

Another approach is to retain the complete linkage structure during RL training. \cite{Tanaka:2025} modeled the linkage explicitly in MJX, while \cite{Amadio:2025} used a fully modeled mechanism in the Isaac Lab. These studies demonstrate that closed-loop mechanisms can be incorporated into modern parallel RL simulators. However, the extent to which explicit linkage modeling improves policy transfer over a simpler revolute-joint approximation has not yet been clearly quantified.

\subsection{Sim-to-Real Transfer}
\textcolor{black}{A wide range of Sim-to-Real methods generally address model mismatch through parameter identification \cite{Khorshidi:2025,Mori:2025,Martinez:2026}, domain randomization \cite{Tobin:2017}, or adaptation \cite{Kumar:2021}. These approaches can improve robustness to modeling errors, but they do not by themselves clarify which physical effects should be explicitly modeled. For linkage-driven humanoids, understanding the magnitude and motion dependence of linkage-induced joint dynamics is therefore complementary to these approaches.}

Accordingly, rather than treating the effects of linkage mechanisms entirely as uncertainty, we analytically derive their configuration-dependent contributions and incorporate them into a joint-space dynamics model. This formulation enables us to evaluate when a simplified revolute-joint approximation is insufficient and provides a basis for selecting physically meaningful \textcolor{black}{model parameters and uncertainty ranges for Sim-to-Real methods.}

\section{Joint-Space Dynamics of Linkage-Driven Systems}
\newcommand{\trans}{^{\mathsf T}}

\newcommand{\qj}{\bm{q}_{\mathrm{j}}}
\newcommand{\qr}{\bm{q}_{\mathrm{r}}}
\newcommand{\qa}{\bm{q}_{\mathrm{a}}}

\newcommand{\qjs}{q_{\mathrm{j}}}
\newcommand{\qrs}{q_{\mathrm{r}}}
\newcommand{\qas}{q_{\mathrm{a}}}

\newcommand{\tauj}{\bm{\tau}_{\mathrm{j}}}
\newcommand{\taur}{\bm{\tau}_{\mathrm{r}}}
\newcommand{\taua}{\bm{\tau}_{\mathrm{a}}}
\newcommand{\taupdj}{\bm{\tau}_{\mathrm{PDj}}}

\newcommand{\taujs}{\tau_{\mathrm{j}}}

\newcommand{\Jjr}{\bm{J}_{1}}
\newcommand{\Jra}{\bm{J}_{2}}
\newcommand{\Jja}{\bm{J}}

\newcommand{\Ia}{\bm{I}_{\mathrm{a}}}
\newcommand{\Ir}{\bm{I}_{\mathrm{r}}}
\newcommand{\Iconst}{\bm{I}_{\mathrm{const}}}

\newcommand{\taufA}[1]{%
  \bm{\tau}_{\mathrm{f,a}}\!\left(#1\right)}
\newcommand{\taufR}[1]{%
  \bm{\tau}_{\mathrm{f,r}}\!\left(#1\right)}
\newcommand{\taufJ}[1]{%
  \bm{\tau}_{\mathrm{f,j}}\!\left(#1\right)}

\newcommand{\Meq}{\bm{M}_{\mathrm{eq}}}
\newcommand{\heq}{\bm{h}_{\mathrm{eq}}}
\newcommand{\taufEq}{\bm{\tau}_{\mathrm{f,eq}}}

\newcommand{\Meqs}{M_{\mathrm{eq}} }
\newcommand{\heqs}{h_{\mathrm{eq}} }

\newcommand{\GeometricMaps}{%
  \qr=f_{1}(\qj),
  \qquad
  \qa=f_{2}(\qr)}

\newcommand{\CompositeJacobian}{%
  \Jja \coloneqq \Jra\Jjr}

\newcommand{\CompositeJacobianDerivative}{%
  \dot{\Jja}
  =
  \dot{\Jra}\Jjr
  +
  \Jra\dot{\Jjr}}

This section derives a joint-space representation of the transmission dynamics while explicitly considering the geometry, inertia, and friction of the linkage mechanism.

\subsection{Geometric mapping}
The transmission system is divided into two geometric mappings using three sets of generalized coordinates: the joint coordinates $\qj$, the linkage-input coordinates $\qr$, and the actuator coordinates $\qa$. All coordinates are represented as vectors to account for mechanisms in which multiple actuators and multiple joint axes are coupled. 

For simplicity, $\qj$, $\qr$, and $\qa$ are assumed to have the same dimension in the following derivation. The geometric mappings are defined as
\begin{equation}
  \GeometricMaps,
  \label{eq:geometric_maps}
\end{equation}
and the corresponding Jacobian matrices are
\begin{equation}
  \Jjr \coloneqq \frac{\partial f_{1}}{\partial \qj} =  \frac{\partial \qr}{\partial \qj},
  \qquad
  \Jra \coloneqq \frac{\partial f_{2}}{\partial \qr} =  \frac{\partial \qa}{\partial \qr}.
  \label{eq:individual_jacobians}
\end{equation}
The composite Jacobian from the joint coordinates to the actuator coordinates is
\begin{equation}
  \CompositeJacobian 
   = \frac{\partial \qa}{\partial \qr}\frac{\partial \qr}{\partial \qj} 
  \label{eq:composite_jacobian}
\end{equation}
and its time derivative is
\begin{equation}
  \CompositeJacobianDerivative.
  \label{eq:composite_jacobian_derivative}
\end{equation}
The corresponding velocity relations are
\begin{equation}
  \dot{\qr} = \Jjr\dot{\qj},
  \qquad
  \dot{\qa} = \Jra\dot{\qr} = \Jja\dot{\qj}.
  \label{eq:velocity_maps}
\end{equation}
Differentiating these relations yields
\begin{equation}
  \ddot{\qr} = \Jjr\ddot{\qj} + \dot{\Jjr}\dot{\qj},
  \qquad
  \ddot{\qa} = \Jja\ddot{\qj} + \dot{\Jja}\dot{\qj}.
  \label{eq:acceleration_maps}
\end{equation}
The formulation in Eqs.~\eqref{eq:geometric_maps}--\eqref{eq:acceleration_maps} also includes a fixed-ratio gear transmission as a special case. For such a transmission, the geometric mapping is linear, and the corresponding Jacobian is constant.

\subsection{Power balance of the transmission system}
The actuator-side and linkage-input-side inertia matrices, $\Ia$ and $\Ir$, are assumed to be constant and symmetric in their respective coordinate systems. In addition, elastic energy storage in the transmission system can be neglected. Under these assumptions, the power balance of the entire transmission system is expressed as
\begin{align}
  \dot{\qa}\trans\taua={}&
  \dot{\qj}\trans\tauj + \frac{\mathrm{d}}{\mathrm{d}t}
  \left(
    \frac{1}{2}\dot{\qa}\trans \Ia \dot{\qa} +
    \frac{1}{2}\dot{\qr}\trans \Ir \dot{\qr}
  \right)
  \notag\\
  &+
  \dot{\qa}\trans \taufA{\dot{\qa}}+
  \dot{\qr}\trans \taufR{\dot{\qr}}+
  \dot{\qj}\trans \taufJ{\dot{\qj}}.
  \label{eq:transmission_power_balance}
\end{align}
Here, $\taufA{\dot{\qa}}$, $\taufR{\dot{\qr}}$ and $\taufJ{\dot{\qj}}$ denote the generalized friction torques expressed in the actuator, linkage-input, and joint coordinates, respectively.

Substituting Eqs.~\eqref{eq:velocity_maps} and \eqref{eq:acceleration_maps} into Eq.~\eqref{eq:transmission_power_balance} gives the joint-level torque transmitted to the joint coordinates:
\begin{align}
  \tauj
  ={}&
  \notag
  \Jja\trans\left( \taua - \taufA{\Jja\dot{\qj}}\right)
  - \left(\Jja\trans\Ia\Jja + \Jjr\trans\Ir\Jjr \right)\ddot{\qj}\\
  &
  - \left(\Jja\trans\Ia\dot{\Jja} + \Jjr\trans\Ir\dot{\Jjr}\right)\dot{\qj}
  - \Jjr\trans\taufR{\Jjr\dot{\qj}} - \taufJ{\dot{\qj}}.
  \label{eq:joint_torque_full}
\end{align}
The transpose of the composite Jacobian, $\Jja\trans$, maps the actuator torque into the joint coordinates and represents the torque-transmission relationship of the complete transmission system.

\subsection{Equivalent joint-space terms}\label{subsec:js-dynamics}
The actuator-side and linkage-side inertias reflected into the joint coordinates are represented by the equivalent joint-space inertia matrix
\begin{equation}
  \Meq(\qj)
  \coloneqq
  \Jja\trans\Ia\Jja 
  +
  \Jjr\trans\Ir\Jjr.
  \label{eq:equivalent_inertia}
\end{equation}
The velocity-dependent term induced by the nonlinear geometry is defined as
\begin{equation}
  \heq(\qj,\dot{\qj})
  \coloneqq
  \left(
    \Jja\trans\Ia\dot{\Jja}
    +
    \Jjr\trans\Ir\dot{\Jjr}
  \right)
  \dot{\qj}.
  \label{eq:geometric_velocity_term}
\end{equation}

The friction torques expressed in the actuator, linkage-input, and joint coordinates are combined into the equivalent joint-space friction torque
\begin{equation}
  \taufEq(\qj,\dot{\qj}) \coloneqq 
  \Jja\trans \taufA{\Jja\dot{\qj}}
  + \Jjr\trans \taufR{\Jjr\dot{\qj}}
  + \taufJ{\dot{\qj}}
   .
  \label{eq:equivalent_friction}
\end{equation}
Using Eqs.~\eqref{eq:equivalent_inertia}--\eqref{eq:equivalent_friction}, the joint-level dynamics can be
compactly expressed as
\begin{equation}
  \tauj = \Jja\trans\taua - \Meq(\qj)\ddot{\qj} - \heq(\qj,\dot{\qj}) - \taufEq(\qj,\dot{\qj}).
  \label{eq:joint_torque_compact}
\end{equation}
Eq.~\eqref{eq:joint_torque_compact} shows that the linkage mechanism affects the joint-level dynamics through four factors: the state-dependent torque transmission $\Jja\trans\taua$, the equivalent joint inertia $\Meq$, the geometry-induced velocity-dependent term $\heq$, and the friction torques mapped into the joint coordinates $\taufEq$.

\subsection{Models with Different Levels of Approximation}\label{subsec:model_approximation}
To evaluate when explicit linkage modeling is necessary, we construct three models with different levels of approximation based on Eq.~\eqref{eq:joint_torque_compact}. The terms retained or approximated in each model are summarized in Table~\ref{tab:sysid_models}.

In $\mathcal{M}_1$, the linkage mechanism is approximated by an equivalent serial-chain model. The commanded joint torque is represented by the output of a joint-level PD controller, $\taupdj$, while the transmission inertia is approximated by a constant diagonal matrix, $\Iconst$, and friction is represented by the joint-space model $\taufJ{\dot{\qj}}$. This model corresponds to the commonly used simulation representation in which the linkage transmission is replaced by directly actuated revolute joints \cite{Unitree:G1,Booster:T1}.

Model $\mathcal{M}_2$ retains the state-dependent torque mapping, $\Jja\trans\taua$, \textcolor{black}{while approximating the configuration-dependent equivalent inertia as a constant and neglecting the geometry-induced velocity-dependent terms. }A similar treatment has been employed in \cite{Lutz:2025,Zhang:2025}.

In contrast, $\mathcal{M}_3$ retains all terms in
Eq.~\eqref{eq:joint_torque_compact}. The experimental conditions and the parameters identified for each model are described in Section~\ref{subsec:sys_id_condition}.

\begin{table}
  \centering
  \setlength{\tabcolsep}{8pt}
  \renewcommand{\arraystretch}{1.3}
  \caption{Comparison of the transmission models used in the system
  identification experiments.}
  \label{tab:sysid_models}
  \begin{tabular}{c|c|c|c|c}
    \hline
    Model
    &
    $\Jja\trans\taua$
    &
    $\Meq(\qj)\ddot{\qj}$
    &
    $\heq(\qj,\dot{\qj})$
    &
    $\taufEq(\qj,\dot{\qj})$
    \\
    \hline
    $\mathcal{M}_1$
    &
    $\thickapprox \taupdj$
    &
    $\thickapprox \Iconst\ddot{\qj}$
    &
    Neglected
    &
    $\thickapprox \taufJ{\dot{\qj}}$
    \\
    $\mathcal{M}_2$
    &
    $\Jja\trans\taua$
    &
    $\thickapprox \Iconst\ddot{\qj}$
    &
    Neglected
    &
    $\thickapprox \taufJ{\dot{\qj}}$
    \\
    $\mathcal{M}_3$
    &
    $\Jja\trans\taua$
    &
    $\Meq(\qj)\ddot{\qj}$
    &
    $\heq(\qj,\dot{\qj})$
    &
    $\taufEq(\qj,\dot{\qj})$
    \\
    \hline
  \end{tabular}
\end{table}

\section{Application to a Humanoid Lower-Body Linkage}
The joint-space dynamics derived in Section~\ref{subsec:js-dynamics} are applied to the lower-body linkage mechanisms of a life-size humanoid robot, \textcolor{black}{RHP Kaleido7 (RHP7), developed by Kawasaki Heavy Industries, }which has a total mass of approximately 85~kg and 32 degrees of freedom.
This section first describes the mechanical configuration and transmission mechanisms of the robot's lower body. The analytical Jacobians required to represent the transmission characteristics are then derived, and the general joint-space dynamics are specialized to these mechanisms.

\begin{figure*}
  \begin{center}
    \includegraphics[width=180mm, trim=0mm 65mm 0mm 0mm, clip]{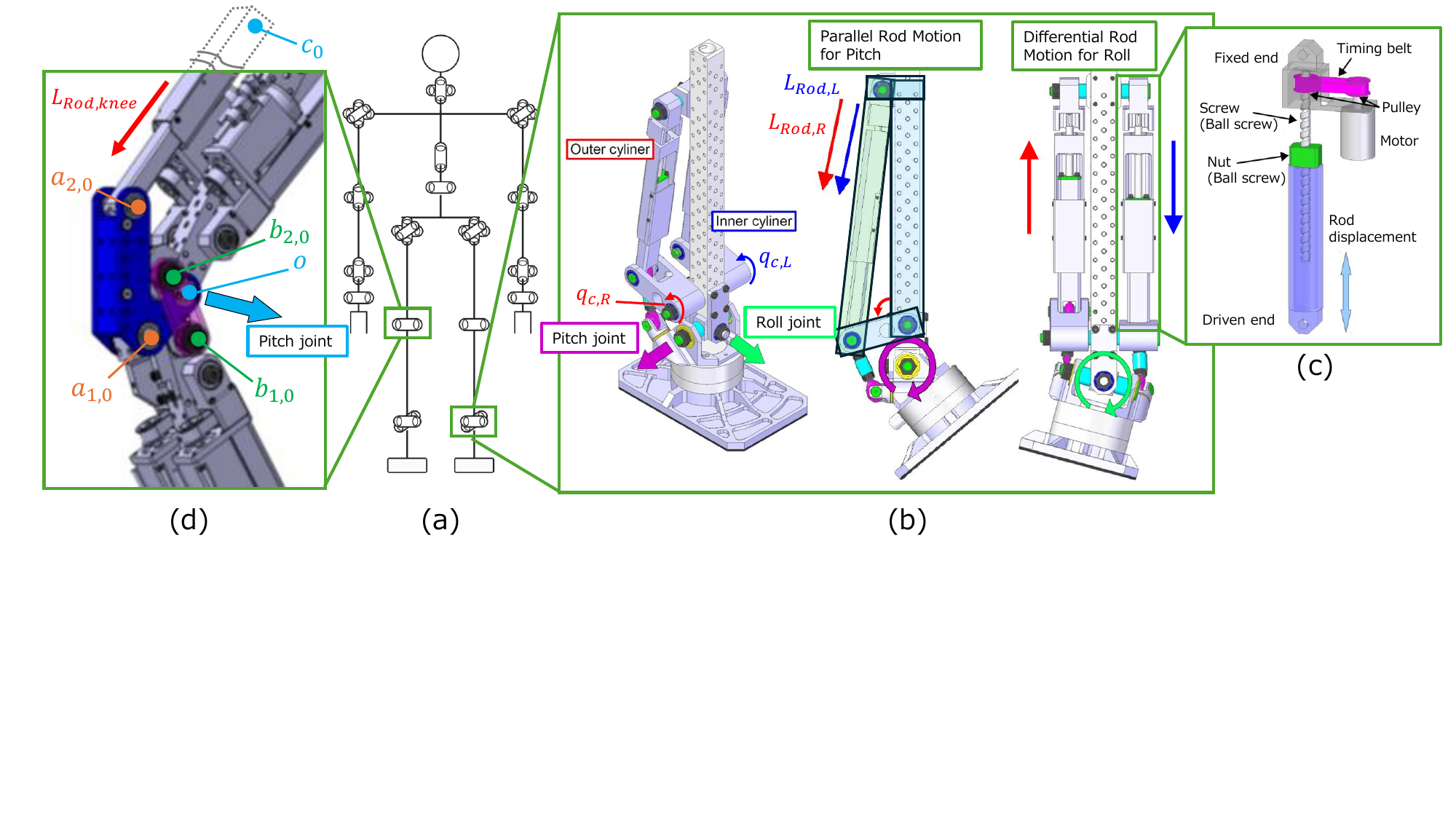}
  \end{center}
  \caption{(a) Kinematic configuration of \textcolor{black}{RHP7}, (b) closed-linkage mechanism for crotch and ankle roll/pitch joints, (c) linear actuator unit, and (d) cross-linkage mechanism for the knee pitch joint. Parts of this figure were adapted from \cite{Benallegue:2025} and modified by the authors.}
  \label{fig_robot7_leg_linkage}
\end{figure*}

\subsection{Hardware and Transmission Overview}
Each leg of \textcolor{black}{RHP7} has six joints: crotch yaw, roll, and pitch; knee pitch; and ankle roll and pitch, as shown in Fig.~\ref{fig_robot7_leg_linkage}(a). Except for the crotch yaw, these joints are driven by linear actuators through two types of linkage mechanisms. Each linear actuator consists of an electric motor, a timing belt, a ball screw, and a rod, as illustrated in Fig.~\ref{fig_robot7_leg_linkage}(c). In these mechanisms, external joint loads are transmitted to the ball screws primarily as axial loads through the linkage mechanisms. This configuration provides high resistance to impact loads induced by sudden contact \cite{Kakiuchi:2017}.

The crotch and ankle roll/pitch joints are driven by coupled linkage mechanisms, as shown in Fig.~\ref{fig_robot7_leg_linkage}(b). Two linear actuators mounted on either side of the leg frame jointly generate the roll and pitch motions.

The knee pitch joint is driven by a cross-linkage mechanism, as shown in Fig.~\ref{fig_robot7_leg_linkage}(d). Two electric motors drive a common ball screw, and the resulting rod displacement is converted into knee rotation through the mechanism~\cite{Ueki:2020}.

\subsection{Analytical Jacobians}
\subsubsection{Crotch and Ankle Roll/Pitch}
The linkage mechanisms of the crotch and ankle roll/pitch joints can each be decomposed into two sublinkages: a parallel four-bar linkage and a triangular linkage. 
Let
$\qr=[L_\mathrm{Rod,L},L_\mathrm{Rod,R}]\trans$
and
$\bm{q}_\mathrm{c}=[q_\mathrm{c,L}, q_\mathrm{c,R}]\trans$
where $L_\mathrm{Rod,L}$ and $L_\mathrm{Rod,R}$ denote the left and right rod lengths, respectively, and $q_\mathrm{c,L}$ and $q_\mathrm{c,R}$ denote the internal linkage coordinates shown in Fig. \ref{fig_robot7_leg_linkage}(b).
The analytical Jacobian from $\qj$ to $\qr$ can be written as
\begin{equation}
\frac{\partial\, \qr}{\partial \bm{q}_j}= 
\begin{bmatrix}
   \tfrac{\partial\, L_\mathrm{Rod,L}}{\partial q_\mathrm{c,L}} & 0 \\
   0 & \frac{\partial\, L_\mathrm{Rod,R}}{\partial q_\mathrm{c,R}}
\end{bmatrix}
\frac{\partial\, \bm{q}_\mathrm{c}}{\partial \qj} = \bm{J}_{\mathrm{RP}}.
\label{eq:right_length_jacobian}
\end{equation}
The expression for $\partial\bm{q}_\mathrm{c}/\partial\qj$ is provided in \cite{Lutz:2025}.

\subsubsection{Knee Pitch}
For the knee mechanism, $\qrs=L_{\mathrm{Rod,knee}}$ denotes the rod length. The constant vectors $\bm{a}_{1,0}$, $\bm{a}_{2,0}$, $\bm{b}_{1,0}$, $\bm{b}_{2,0}$, and $\bm{c}_0$ define the reference geometry shown in Fig.~\ref{fig_robot7_leg_linkage}(d). Let $\mathcal{C}(\bm{p}_0,r_0,\bm{p}_1,r_1)$ denote the physically valid intersection of two circles centered at $\bm{p}_0$ and $\bm{p}_1$ with radii $r_0$ and $r_1$, respectively. The forward kinematics is written as
\begin{subequations}
\begin{align}
\bm{a}_2 &=
\mathcal{C}
\left(
\bm{0},\lVert\bm{a}_{2,0}\rVert,
\bm{c}_0,L_{\mathrm{Rod,knee}}
\right),                                                   \\
\bm{a}_1 &=
\bm{R}\!\left[-\angle(\bm{a}_2,\bm{a}_{2,0})\right]
\bm{a}_{1,0},                                              \\
\bm{b}_1 &=
\mathcal{C}
\left(
\bm{b}_{2,0},\lVert\bm{b}_{1,0}-\bm{b}_{2,0}\rVert,
\bm{a}_1,\lVert\bm{a}_{1,0}-\bm{b}_{1,0}\rVert
\right),                                                   \\
\qjs
&=
\angle
\left(
\bm{a}_{1,0}-\bm{b}_{1,0},
\bm{a}_1-\bm{b}_1
\right)
=
f_{\mathrm{k}}(L_{\mathrm{Rod,knee}}),
\end{align}
\label{eq:knee_forward_kinematics}
\end{subequations}
where $\bm{R}(\theta)$ is the two-dimensional rotation matrix and
$\angle(\bm{u},\bm{v})
=\cos^{-1}\!\left(
\bm{u}^{\mathsf T}\bm{v}/
(\lVert\bm{u}\rVert\lVert\bm{v}\rVert)
\right)$. Note that the forward kinematics of the cross knee linkage mechanism can be solved analytically to obtain $\qjs$ from $L_{\mathrm{Rod,knee}}$.
Accordingly, the Jacobian from the rod length to the knee joint angle is
\begin{equation}
J_{\mathrm{knee}}=\frac{\partial \qjs}{\partial L_{\mathrm{Rod,knee}} }.
\label{eq:knee_jacobian}
\end{equation}

\subsection{Specialized Joint-Space Dynamics}
For the crotch and ankle roll/pitch mechanisms, the overall transmission is decomposed into two mappings. The first mapping, $f_1(\cdot)$, represents the linkage mechanism shown in Fig.~\ref{fig_robot7_leg_linkage}(b), whereas the second mapping, $f_2(\cdot)$, represents the motor-to-rod transmission shown in Fig.~\ref{fig_robot7_leg_linkage}(c). Assuming that the motor-to-rod transmission ratio $G_{\mathrm{RP}}$ is constant, the corresponding Jacobians are given by
\begin{equation}
  \Jjr = \bm{J}_{\mathrm{RP}},
  \qquad
  \Jra = G_{\mathrm{RP}}\bm{E}_2,
  \label{eq:individual_jacobians_robot7_RP}
\end{equation}
where $\bm{E}_2$ denotes the two-dimensional identity matrix. Assuming that the two linear actuators have identical motor armature inertias, denoted by $I_{\mathrm{mot,RP}}$, the actuator-side inertia matrix is given by $\Ia=I_{\mathrm{mot,RP}}\bm{E}_2$. Under these assumptions, Eqs. (\ref{eq:equivalent_inertia}) and (\ref{eq:geometric_velocity_term}) reduce to
\begin{equation}
  \Meq(\qj) = \bm{J}_{\mathrm{RP}}\trans\left( I_{\mathrm{mot,RP}}G_{\mathrm{RP}}^2\bm{E}_2 + \Ir \right)\bm{J}_{\mathrm{RP}},
  \label{eq:equivalent_inertia_robot7_RP}
\end{equation}
\begin{equation}
  \heq(\qj,\dot{\qj}) = \left( \bm{J}_{\mathrm{RP}}\trans \left(I_{\mathrm{mot,RP}}G_{\mathrm{RP}}^2\bm{E}_2 + \Ir\right) \dot{\bm{J}}_{\mathrm{RP}} \right)
  \dot{\qj}.
  \label{eq:geometric_velocity_term_robot7_RP}
\end{equation}
\textcolor{black}{Note that Eq. (\ref{eq:equivalent_inertia_robot7_RP}) and the matrix term of Eq. (\ref{eq:geometric_velocity_term_robot7_RP}) become diagonal when $\Ir$ is assumed to be a symmetric matrix with equal diagonal entries. See the Appendix for details.}

The knee pitch transmission does not involve actuator coupling; therefore, all the corresponding equations reduce to scalar form. The two Jacobians are expressed as
\begin{equation}
    J_1=1/J_{\mathrm{knee}},
    \qquad
    J_2=G_{\mathrm{knee}}.
    \label{eq:individual_jacobians_robot7_knee}
\end{equation}

Accordingly, Eqs.~(\ref{eq:equivalent_inertia}) and (\ref{eq:geometric_velocity_term}) reduce to
\begin{equation}
  \Meqs(\qjs) = \tfrac{1}{J_{\mathrm{knee}}^2} \left( I_{\mathrm{mot,knee}}G_{\mathrm{knee}}^2 + I_{\mathrm{r}}  \right),
  \label{eq:equivalent_inertia_robot7_knee}
\end{equation}
\begin{equation}
  \heqs(\qjs,\dot{\qjs}) = -\tfrac{\dot{J}_{\mathrm{knee}}}{J_{\mathrm{knee}}^3} \left( I_{\mathrm{mot,knee}}G_{\mathrm{knee}}^2 + I_{\mathrm{r}}  \right) \dot{\qjs}.
  \label{eq:geometric_velocity_term_robot7_knee}
\end{equation}

\section{Evaluation Methodology}
Simulation and real experiments were conducted to investigate the effects of the linkage mechanisms on the joint-level dynamics. In the simulation evaluation, the reflected-inertia torque and the velocity-dependent torque were calculated and compared with the joint torque generated in the simulation to assess the significance of these linkage-induced dynamic terms. Because \textcolor{black}{RHP7} is not equipped with joint torque sensors, the effects of the linkage mechanisms could not be directly evaluated from measured joint torques. Instead, a system identification experiment was conducted by minimizing the discrepancy between the joint angle responses of the real robot and those predicted by the simulation models. The three models, $\mathcal{M}_1$, $\mathcal{M}_2$, and $\mathcal{M}_3$, summarized in Table~\ref{tab:sysid_models}, were identified and subsequently evaluated using separate validation trajectories.

\subsection{Simulation Evaluation}
\begin{table}
  \centering
  \setlength{\tabcolsep}{7pt}
  \renewcommand{\arraystretch}{1.3}
  \caption{Parameters of the simulation evaluation.}
  \label{tab:simulation_params}
  \begin{tabular}{c|c|c|c|c}
    \hline
    &Pgain&Dgain&Armature&Damping\\
    \hline
    & Nm/(rad) & Nm/(rad/s) & kgm$^2$ & Nm/(rad/s)\\
    \hline
    Crotch Pitch& 2000 & 40 & 0.136 & 0.2\\
    Knee Pitch& 2000 & 40 & 0.296 & 0.2\\
    Ankle Pitch& 1000 & 30 & 0.136 & 0.2\\
    \hline
  \end{tabular}
\end{table}

\textcolor{black}{RHP7} was simulated using MuJoCo~\cite{Todorov:2012}. The linkage-induced torque terms were evaluated for the crotch pitch, knee pitch, and ankle pitch joints. The physics simulation was performed at 10~kHz, while the joint-level controller was updated at 500~Hz.
\begin{equation}
  \taujs = K_\mathrm{p} \left( \qjs^{\mathrm{ref}} - \qjs \right) - K_\mathrm{d}\dot{\qjs} - I_\mathrm{const}\ddot{\qjs} - D\dot{\qjs},
  \label{eq:nominal_pd}
\end{equation}
where $K_\mathrm{p}$, $K_\mathrm{d}$, $I_\mathrm{const}$, and $D$ denote the proportional gain, derivative gain, constant armature inertia, and viscous friction coefficient, respectively. Eq.~\eqref{eq:nominal_pd} was evaluated independently for each joint; therefore, all quantities in the equation are scalars. The parameter values used for the three evaluated joints are summarized in Table~\ref{tab:simulation_params}.

A periodic squat trajectory with a cycle duration of 1~s was generated using a piecewise-constant acceleration profile. To evaluate the linkage-induced dynamic terms with different motion ranges and dynamic conditions, the acceleration amplitude was varied from 1.0 to 10.0~rad/s$^2$. This resulted in knee flexion excursions ranging from 7.2 to 71.6~deg.

The reflected-inertia torque and velocity-dependent torque in Eqs.~\eqref{eq:equivalent_inertia_robot7_RP}--\eqref{eq:geometric_velocity_term_robot7_knee} were then calculated from the recorded joint positions, velocities, and accelerations. 
For comparison, these terms were also calculated using a constant-Jacobian approximation. The constant Jacobian was defined as the \textcolor{black}{time-averaged Jacobian over the evaluation period from 3 to 13 s} and was held fixed throughout the evaluated motion; consequently, its time derivative was set to zero.

For quantitative comparison, the motion was divided into low- and high-excitation intervals of $3\leq t<8$~s and $8\leq t\leq13$~s, respectively. We define the change in reflected-inertia torque as
\begin{equation}
  \Delta\tau_{\mathrm{reflected}}
  =
  \tau_{\mathrm{reflected}}^{\mathrm{state}}
  -
  \tau_{\mathrm{reflected}}^{\mathrm{const}},
  \label{eq:def_delta_tau}
\end{equation}
\textcolor{black}{where $\tau_{\mathrm{reflected}}^*$ denotes the component of $\Meq(\qj)\ddot{\qj}$ corresponding to the evaluated joint, and the superscripts denote calculations using the state-dependent and constant Jacobians, respectively. The root mean square (RMS) values of $\Delta\tau_{\mathrm{reflected}}$ and $\tau_{\mathrm{vel}}$, defined as the component of $\heq(\qj,\dot{\qj})$ corresponding to the evaluated joint, were calculated over each interval.}

\subsection{System Identification Evaluation}\label{subsec:sys_id_condition}
Inspired by the evaluation approach in~\cite{Duclusaud:2025}, we conducted system identification experiments to investigate whether explicitly considering the linkage mechanisms improves the reproduction of the real hardware response. As in the simulation evaluation, the crotch pitch, knee pitch, and ankle pitch joints were considered. The three models, $\mathcal{M}_1$, $\mathcal{M}_2$, and $\mathcal{M}_3$, are described below.

\subsubsection{$\mathcal{M}_1$, serial-chain model} In $\mathcal{M}_1$, the linkage mechanisms are approximated by conventional revolute joints, and their state-dependent transmission characteristics are neglected. Accordingly, the joint torque is modeled as a modified form of Eq.~\eqref{eq:nominal_pd}:
\begin{equation}
  \taujs = K_\mathrm{p} \left( \qjs^{\mathrm{ref}} - \qjs \right) - K_\mathrm{d}\dot{\qjs} - F_\mathrm{c}\mathrm{sign}(\dot{\qjs})
  - I_\mathrm{const}\ddot{\qjs} - D\dot{\qjs},
  \label{eq:m1_pd}
\end{equation}
where $F_\mathrm{c}$ is the Coulomb friction coefficient. $K_\mathrm{p}$, $K_\mathrm{d}$, and $F_\mathrm{c}$ were identified, whereas $I_\mathrm{const}$ and $D$ were fixed at the values listed in Table~\ref{tab:simulation_params}. Although $K_\mathrm{d}$ and $D$ both appear as velocity-proportional terms in Eq.~\eqref{eq:m1_pd}, we kept $D$ fixed to maintain a stable simulation response.

\subsubsection{$\mathcal{M}_2$, state-dependent torque mapping model} In $\mathcal{M}_2$, the rod-level PD controller computes the rod forces, which are mapped to the joint space through the configuration-dependent Jacobian:
\begin{align}
  \tauj = \Jjr\trans\left( \bm{K}_\mathrm{p,r} \left( \qr^{\mathrm{ref}} - \qr \right) - \notag \bm{K}_\mathrm{d,r}\dot{\qr} \right) \\
    - \bm{I}_\mathrm{const}\ddot{\qj} - \bm{D}\dot{\qj} - \bm{F}_\mathrm{c}\mathrm{sign}(\dot{\qj}).
  \label{eq:m2_pd}
\end{align}
Here, $\bm{K}_\mathrm{p,r}$ and $\bm{K}_\mathrm{d,r}$ are the proportional and derivative gains of the rod-level controller, respectively. For the coupled crotch and ankle joints, $\bm{I}_{\mathrm{const}}$, $\bm{D}$, and $\bm{F}_{\mathrm{c}}$ are $2\times2$ diagonal matrices, whereas they reduce to scalars for the knee pitch joint. The appropriate Jacobian $\Jjr$ was selected for each joint from Eqs.~\eqref{eq:individual_jacobians_robot7_RP} and \eqref{eq:individual_jacobians_robot7_knee}. The diagonal elements of $\bm{D}$ and $\bm{F}_{\mathrm{c}}$ corresponding to the pitch joints were treated as identification parameters.

\subsubsection{$\mathcal{M}_3$, full linkage dynamics model} In $\mathcal{M}_3$, all effects of the linkage mechanism are considered:
\begin{align}
  \tauj = \Jjr\trans\left( \bm{K}_\mathrm{p,r} \left( \qr^{\mathrm{ref}} - \qr \right) -  \bm{K}_\mathrm{d,r}\dot{\qr} \right) \notag \\
    - \Meq(\qj)\ddot{\qj} - \heq(\qj,\dot{\qj}) \notag \\
    - \Jjr\trans\left( \bm{D}_r\Jjr\dot{\qj} + \bm{F}_\mathrm{c,r}\mathrm{sign}(\Jjr\dot{\qj}) \right) \notag \\
    - \bm{D}\dot{\qj} - \bm{F}_\mathrm{c}\mathrm{sign}(\dot{\qj}).
  \label{eq:m3_pd}
\end{align}
Here, $\bm{D}_{\mathrm{r}}$ and $\bm{F}_{\mathrm{c,r}}$ denote the viscous and Coulomb friction coefficients acting along the actuator rods, respectively, and are represented as diagonal matrices. The appropriate expressions for $\Meq(\qj)$ and $\heq(\qj,\dot{\qj})$ were selected according to the joint under consideration from Eqs.~(\ref{eq:equivalent_inertia_robot7_RP}), (\ref{eq:geometric_velocity_term_robot7_RP}), (\ref{eq:equivalent_inertia_robot7_knee}), and (\ref{eq:geometric_velocity_term_robot7_knee}). The identified parameter set comprised the rod-side viscous friction, rod-side Coulomb friction, joint-side viscous friction, joint-side Coulomb friction, and the relevant element of the rod-inertia matrix $\bm{I}_{\mathrm{r}}$ in Eqs. (\ref{eq:equivalent_inertia_robot7_RP}) and (\ref{eq:equivalent_inertia_robot7_knee}). Thus, five parameters were identified for each evaluated pitch joint.

In the MuJoCo implementation of $\mathcal{M}_3$, the diagonal entries of $\Meq(\qj)$ were updated as joint armature parameters at each simulation step. The geometry-induced velocity-dependent term, $\heq(\qj,\dot{\qj})$, was represented using state-dependent joint damping.

The selection of PD gains is critical for learning-based control and Sim-to-Real transfer~\cite{Duclusaud:2025}. Low PD gains are desirable for improving robot backdrivability and compliance; however, they also reduce trajectory-tracking performance and make the robot response more sensitive to modeling errors. Therefore, in the real-robot experiments, the rod-level gains implemented in the hardware controller were set to \textcolor{black}{$K_\mathrm{p,r}=1.082\times10^5$ N/m (crotch and ankle), $1.127\times10^5$ N/m (knee), $K_\mathrm{d,r}=2.164\times10^3$ Ns/m (crotch and ankle), and $2.254\times10^3$ Ns/m (knee), respectively. }These gains were one-tenth of the values that allowed \textcolor{black}{RHP7} to maintain a standing posture \textcolor{black}{with constant joint-angle references.} With these reduced gains, the robot could no longer maintain the standing posture without external support. In $\mathcal{M}_2$ and $\mathcal{M}_3$, all diagonal entries of $\bm{K}_{\mathrm{p,r}}$ and $\bm{K}_{\mathrm{d,r}}$ were set to the corresponding hardware gain values.

The control frequency of \textcolor{black}{RHP7} was 500~Hz. At each control step, the joint-angle references were converted into the corresponding actuator-rod displacement references. The rod-level PD controller computed actuator torque commands from the rod displacement and velocity. The resulting torque commands were converted into motor-current references and sent to the servo amplifiers.

The data used for system identification were collected while the suspended robot performed a sinusoidal squat motion. The excitation frequency was swept from 0.1 to 0.5~Hz over 10~s, and the maximum knee flexion was 24.0~deg. \textcolor{black}{Suspending the robot eliminated ground-contact loads and thereby reduced the influence of load-dependent joint friction \cite{Mori:2023,Duclusaud:2025}, allowing the effects associated with the linkage mechanism to be more clearly isolated.} To evaluate the generalization performance of the identified models, \textcolor{black}{three} additional motions that were not used for identification were recorded for validation: 1) an ankle pitch motion generated using a square-wave reference trajectory, 2) a deep squat motion with a maximum knee flexion of 68.0~deg and \textcolor{black}{3) a large-range stepping motion resembling walking, with foot displacements of 0.31~m vertically and 0.2~m horizontally over 10~s. }\textit{The experimental motions are shown in the supplementary video.} The root mean square error (RMSE) was then calculated over all samples and across the crotch-pitch, knee-pitch, and ankle-pitch joints using the measured and simulated joint angles.

For the system identification, we employed the Tree-structured Parzen Estimator implemented in Optuna \cite{Akiba:2019} with the following cost function: 
\begin{equation}
  \bm{\phi}^{*}=\underset{\bm{\phi}}{\operatorname{arg\,min}}
    \sum_{i=1}^{N}
    \sum_{j \in \mathcal{J}}
    \left(
      q_{\mathrm{meas},i,j}
      -
      q_{\mathrm{sim},i,j}
      \left(
        \bm{\phi}
      \right)
    \right)^2,
  \label{eq:sysid_optimization}
\end{equation}
where $i$ denotes the frame index, $N$ is the total number of frames, and $j \in \mathcal{J}$ denotes the index of the joint considered in the identification. The parameter tuple $\bm{\phi}=(\phi_1,\phi_2,\ldots)$ contains the model parameters to be optimized. The variables $q_{\mathrm{meas},i,j}$ and $q_{\mathrm{sim},i,j}$ are the measured and simulated joint angles, respectively. The simulated responses were obtained by applying the same joint-angle reference trajectories as those used in the real-robot experiments. The optimization was performed for 1,000 trials for each model.

\section{Results and Discussion}
\subsection{Simulation results}
\begin{table}
  \centering
  \setlength{\tabcolsep}{3pt}
  \renewcommand{\arraystretch}{1.3}
  \caption{\textcolor{black}{Root mean square (RMS) values of the change in reflected-inertia torque,
  $\Delta\tau_{\mathrm{reflected}}$, and the velocity-dependent torque,
  $\tau_{\mathrm{vel}}$. Values are reported as low-excitation $\to$ high-excitation. 
  Rel. denotes the RMS value relative to the RMS joint torque.}}
  \label{tab:rms_sim}
  \begin{tabular}{c|c|c|c|c}
    \hline
    & \multicolumn{2}{c|}{$\Delta\tau_{\mathrm{reflected}}$} & \multicolumn{2}{c}{${\tau_\mathrm{vel}}$}\\
    \hline
                &$\mathrm{RMS}$ [N\,m] & Rel. [\%] & $\mathrm{RMS}$ [N\,m] & Rel. [\%] \\
    \hline
    Crotch Pitch& 0.074$\to$0.399 & 0.626$\to$2.249 & 0.035$\to$0.213 & 0.295$\to$1.199 \\
    Knee Pitch& 0.864$\to$4.160 & 1.457$\to$4.258 & 0.515$\to$2.404 & 0.869$\to$2.461 \\
    Ankle Pitch& 0.129$\to$0.630 & 1.300$\to$3.470 & 0.060$\to$0.284 & 0.608$\to$1.563 \\
    \hline
  \end{tabular}
\end{table}

To evaluate the influence of explicitly modeling the linkage mechanisms on \textcolor{black}{joint dynamics}, we examined the inertial and velocity-dependent torque components generated while the robot tracked a prescribed squat trajectory. Table~\ref{tab:rms_sim} shows the RMS values. For all three evaluated joints, the high-excitation RMS values of both linkage-induced terms were \textcolor{black}{4.66--6.12} times their low-excitation values. \textcolor{black}{In addition, under the high-excitation condition, their RMS magnitudes reached 1.20--4.26 $\%$ of the RMS joint torque, suggesting that their contribution may not be negligible.}

\begin{figure}
\centering
\includegraphics[ width=87mm, trim=0mm 0mm 0mm 0mm, clip ]{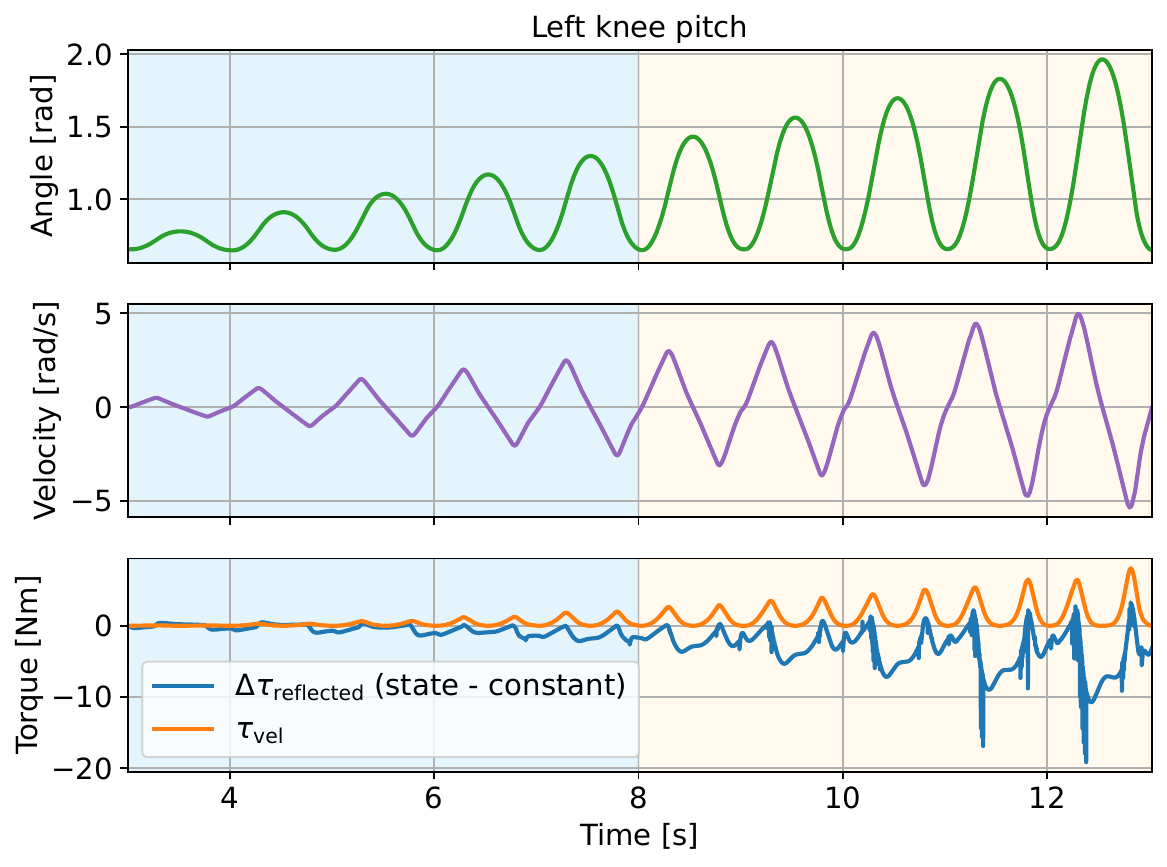}
\caption{\textcolor{black}{Simulation results for the left knee pitch joint during the squat motion: joint angle (top), joint angular velocity (middle), and the change in reflected-inertia torque, $\Delta\tau_{\mathrm{reflected}}$, with the velocity-dependent torque, $\tau_{\mathrm{vel}}$ (bottom). The light-blue and light-orange shaded regions indicate the low- and high-excitation intervals, respectively.} }
\label{fig_sim_result_rev2}
\end{figure}

Among the evaluated joints, the knee pitch joint exhibited the largest absolute RMS values. Fig.~\ref{fig_sim_result_rev2} therefore shows its time-series response in detail. The magnitude of $\Delta\tau_{\mathrm{reflected}}$ increased as the motion amplitude became larger and showed large transients near the extrema of the knee motion, where the prescribed acceleration reversed. This tendency was particularly pronounced during the high-excitation interval.

These results suggest that accounting for the state dependence of the Jacobian becomes important for motions involving large joint excursions. Similarly, the velocity-dependent term cannot be neglected when the robot performs high-speed motions. In contrast, for relatively slow motions confined to a limited region of the joint space, a constant-Jacobian or serial-chain approximation may provide sufficient accuracy. In such operating regions, the remaining modeling error may potentially be covered by domain randomization or parameter identification. However, as the motion becomes faster and covers a wider joint range, explicitly modeling the linkage mechanism is expected to become increasingly important.

\subsection{System Identification Results}
\begin{figure}
    \centering
    \includegraphics[width=87mm]{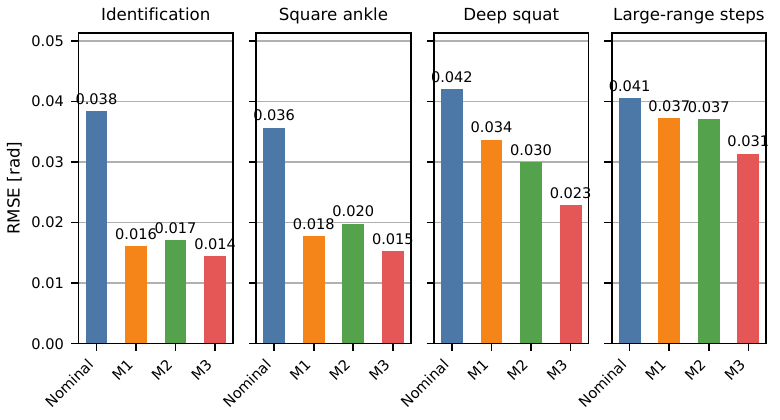}
    \caption{Joint-angle root mean square errors for the identification, square-wave-reference ankle, deep-squat, and large-range stepping motions, shown from left to right. The different models, indicated by different colors, were evaluated using the same motion data.}
    \label{fig_sysid_result_rmse}
\end{figure}

To evaluate whether explicit linkage modeling improves reproduction of the real robot response, system identification was conducted using the three models introduced in Section~\ref{subsec:sys_id_condition}. Fig.~\ref{fig_sysid_result_rmse} shows the RMSEs for the identification and validation motions. The nominal response was calculated using Eq.~\eqref{eq:nominal_pd} with the parameters in Table~\ref{tab:simulation_params}. To approximately reproduce a low-gain control condition, the proportional and derivative gains were set to one-tenth of the nominal values listed in Table~\ref{tab:simulation_params}. \textcolor{black}{Under the identification motion, all identified models, $\mathcal{M}_1$--$\mathcal{M}_3$, reduced the RMSE relative to the nominal model.}

\begin{figure}
    \centering
    \includegraphics[width=87mm,trim=0mm 0mm 0mm 11mm,clip]{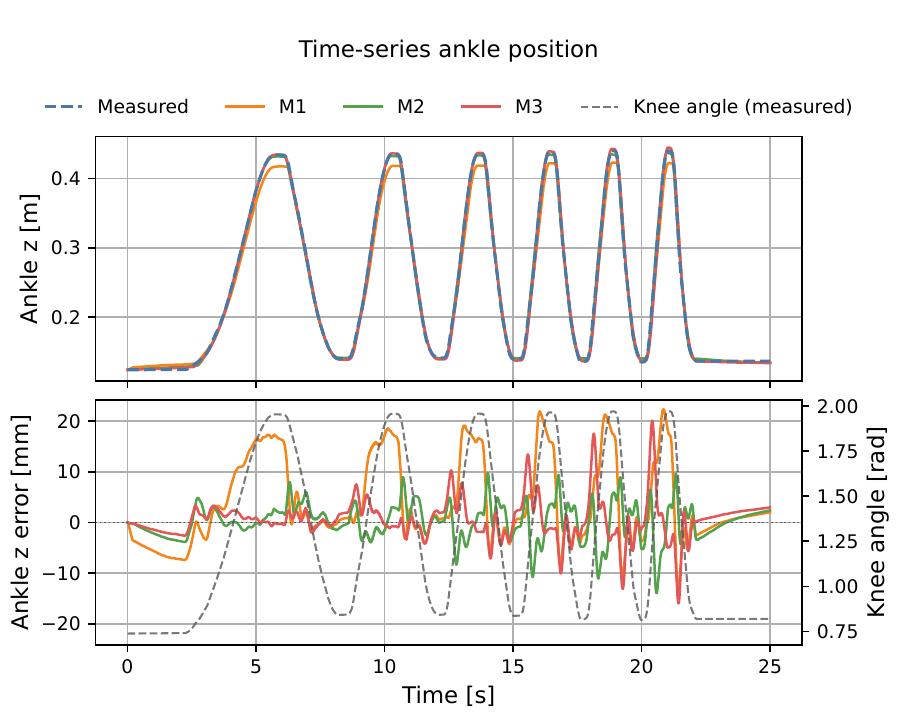}
    \caption{Vertical ankle position (top) and errors between the measured and simulated positions (bottom). The gray dashed line in the bottom panel indicates the knee pitch angle.}
    \label{fig_sysid_result_time_series}
\end{figure}

\textcolor{black}{For the square-wave-reference ankle motion, the RMSEs remained close to those for the identification motion because their motion ranges and velocities were similar. The slightly larger RMSE of $\mathcal{M}_2$ than that of $\mathcal{M}_1$ may indicate that the state-dependent torque mapping alone is not sufficient to improve accuracy when the motion remains close to the identification range.}

\textcolor{black}{In contrast, under the deep-squat condition, $\mathcal{M}_3$ reduced the RMSE from 0.034~rad for $\mathcal{M}_1$ to 0.023~rad, an approximately 32 $\%$ reduction, while $\mathcal{M}_2$ achieved an intermediate RMSE of 0.030~rad. The improvement from $\mathcal{M}_1$ to $\mathcal{M}_2$ indicates an effect of the state-dependent torque mapping, while the further improvement with $\mathcal{M}_3$ indicates the collective contribution of the reflected-inertia, velocity-dependent, and mapped-friction terms.} The joint-angle range of the deep squat was approximately three times larger than that of the identification trajectory, and the motion also involved larger velocities and accelerations. These results suggest that the serial-chain approximation employed in $\mathcal{M}_1$ is insufficient to reproduce the robot response over a wide and dynamic range of motion.

\textcolor{black}{For the large-range stepping motion, which provides an additional out-of-range validation condition, all models showed larger RMSEs, but $\mathcal{M}_3$ again achieved the lowest value. This motion covered a wide configuration range with substantial vertical and horizontal motion, further supporting the trend observed for the deep-squat motion.}

To examine this tendency in more detail, Fig.~\ref{fig_sysid_result_time_series} shows the ankle vertical position during the deep-squat. Because the robot was suspended during the experiment, the vertical position reached its maximum when the knee was most deeply flexed. The discrepancy for $\mathcal{M}_1$ increased around this configuration, where the joint configuration differed substantially from the identification range. This result is consistent with the simulation results in Fig.~\ref{fig_sim_result_rev2}, which showed that the influence of the state-dependent Jacobian becomes more pronounced over a wider range of joint motion.

\section{Conclusion}
This study derived a joint-space dynamics model that explicitly accounts for the nonlinear transmission characteristics of humanoid linkage mechanisms and applied it to the lower-body mechanisms of \textcolor{black}{RHP7}. The simulation results showed that the state-dependent Jacobian and its associated dynamic terms produce non-negligible torque variations, particularly during motions involving large joint excursions, velocities, and accelerations. The system identification and validation experiments further showed that the model based on a serial-chain approximation exhibited larger prediction errors when applied to a deep-squat motion with a substantially wider motion range than the identification trajectory. These findings indicate that the benefit of explicitly modeling linkage mechanisms depends on the operating range and excitation conditions of the target motion. The effects of the proposed model on contact-rich locomotion and policy transfer remain to be evaluated in future work.

\addtolength{\textheight}{-12cm}   

\section*{\textcolor{black}{APPENDIX}}
\textcolor{black}{
In the ankle and crotch linkages, pitch rotation produces equal rod displacements, whereas roll rotation produces equal but opposite rod displacements. Thus, using the time-varying Jacobian elements $\alpha$ and $\beta$, $\bm{J}_{\mathrm{RP}}$ and $\dot{\bm{J}}_{\mathrm{RP}}$ can be expressed as follows. Owing to the bilateral symmetry of the mechanisms, $\Ir$ is approximated by a constant symmetric matrix:
\begin{equation}
  \bm{J}_{\mathrm{RP}}=
  \begin{bmatrix}
    -\alpha & \beta \\
     \alpha & \beta
  \end{bmatrix},
  \quad
  \dot{\bm{J}}_{\mathrm{RP}}=
  \begin{bmatrix}
    -\dot{\alpha} & \dot{\beta} \\
     \dot{\alpha} & \dot{\beta}
  \end{bmatrix},
  \quad
  \Ir=
  \begin{bmatrix}
    \gamma & \delta \\
    \delta & \gamma
  \end{bmatrix}.
  \label{eq:appendix_1}
\end{equation}
Under these assumptions,
\begin{equation}
  \bm{J}_{\mathrm{RP}}\trans\Ir\bm{J}_{\mathrm{RP}}=
  \begin{bmatrix}
    2\alpha^2(\gamma-\delta) & 0 \\
    0 & 2\beta^2(\gamma+\delta)
  \end{bmatrix},
\end{equation}
and
\begin{equation}
  \bm{J}_{\mathrm{RP}}\trans\Ir\dot{\bm{J}}_{\mathrm{RP}}=
  \begin{bmatrix}
    2\alpha\dot{\alpha}(\gamma-\delta) & 0 \\
    0 & 2\beta\dot{\beta}(\gamma+\delta)
  \end{bmatrix}.
\end{equation}
Thus, the roll and pitch components in Eqs.~(\ref{eq:equivalent_inertia_robot7_RP}) and (\ref{eq:geometric_velocity_term_robot7_RP}) are decoupled.}



\bibliographystyle{IEEEtran2etal} %
\bibliography{Humanoids2026}

\end{document}